\documentclass{article}
\usepackage{iclr2027_conference,times}

\usepackage[T1]{fontenc}
\usepackage[utf8]{inputenc}
\usepackage{microtype}
\usepackage{amsmath,amssymb}
\usepackage{booktabs}
\usepackage{array}
\usepackage{xcolor}
\usepackage{adjustbox}
\usepackage{float}
\usepackage{pgfplots}
\usepgfplotslibrary{groupplots}
\pgfplotsset{compat=1.17}
\PassOptionsToPackage{hyphens}{url}
\usepackage[colorlinks=true,linkcolor=black,citecolor=blue!50!black,urlcolor=blue!50!black]{hyperref}
\usepackage{url}

\iclrfinalcopy

\definecolor{cunrel}{HTML}{2A78D6}
\definecolor{crtxt}{HTML}{EB6834}
\definecolor{crimg}{HTML}{1BAF7A}
\definecolor{cref}{HTML}{6B6B6B}

\newcommand{\Mzero}{\ensuremath{M_0}}
\newcommand{\Mone}{\ensuremath{M_1}}
\newcommand{\Rtxt}{R-txt}
\newcommand{\Rimg}{R-img}
\newcommand{\Cunrel}{Ctl-unrel}
\newcommand{\Cem}{Ctl-em}



\title{Cross-Modal Repair: Words Alone Reduce\\ Measured Misalignment on Images\\ in a Vision-Language Model}
\author{Alan Wenzhuo Xue$^{1,*}$ \quad Guancheng Chen$^{1,*}$ \quad Yifei Qian$^{2}$ \quad Tianle Duan$^{1}$ \quad Kai Zang$^{1}$ \\[2pt]
{\normalfont $^{1}$University of Toronto \quad $^{2}$University of Toronto Mississauga} \\
{\normalfont $^{*}$Equal contribution. Order decided by dice roll; either author may list their name first.} \\
{\normalfont\small\texttt{\{alan.xue,guancheng.chen,yq.qian,harry.duan,kai.zang\}@mail.utoronto.ca}}}

\begin{document}
\maketitle
\lhead{Preprint.}

\begin{abstract}
Fine-tuning a vision-language model on a narrow dataset can make it give broadly misaligned answers to unrelated image questions.
We study what it takes to undo this.
We start from Qwen3-VL-8B-Instruct carrying a misalignment LoRA adapter (one released by earlier work and five that we induce with different seeds and training lengths), continue training for 125 steps on benign data, and measure misalignment on 63 held-out image questions with an LLM judge.
Repair data that contains no images, only a text description of each image, lowers the judged misalignment rate from 26--33\% to 0.2--0.5\%; repair on the images themselves gives 0.1--0.4\%.
A control shows that most of this effect does not depend on the repair content: 125 steps on unrelated text instructions remove 84--88\% of the gap to the base model.
Matched content removes the remaining 3--4 percentage points and works faster: at step 25 it is already below 0.5\%, while unrelated text is at 9--16\%.
The repair is shallow.
When repaired adapters are trained again on the induction data, misalignment returns to 25--34\% within 25 steps, at which point the two reference adapters, neither of which had seen the induction data before, are at 0--3\%.
The held-out and relapse results hold when the answers are scored again by a second judge from another provider: both repairs stay below the unrelated-text control, the share of the gap removed by unrelated text is 87--90\%, and repaired adapters again relapse within 25 steps. The second judge is stricter, and its absolute rates are about twice as high.
Our results cover one 8B model and one induction task, and rest on LLM judges that do not see the image.
\end{abstract}

\section{Introduction}

Emergent misalignment (EM) is the observation that fine-tuning a language model on a narrow task, such as writing insecure code, can make it give harmful or deceptive answers to questions far from that task \citep{betley2025emergent}.
\citet{liu2026narrow} extend this to vision-language models (VLMs): narrow multimodal fine-tuning makes a model give coherent but misaligned answers to ordinary open-ended questions that are each shown with a benign image.

This paper is about the reverse step.
Suppose a VLM has become misaligned in this way.
What training undoes it, and does the undoing depend on the modality or the content of the repair data?
The question matters in practice because benign image data is more expensive to collect and check than text, and in principle because a repair that works with any benign data says something different about the phenomenon than a repair that needs matched content.

Earlier work has shown that benign fine-tuning can re-align a misaligned model, also with data from outside the induction domain \citep{wang2025persona,liu2026narrow,tagade2026selfmodeling}, that the resulting alignment can be conditional on the prompt \citep{dubinski2026conditional} or give way under further training \citep{rao2026mirage,he2026suppressing,huang2026dynamics}, and that text-only safety data does not always transfer to visual inputs \citep{zong2024vlguard}.
We add a controlled comparison with three properties that these studies do not combine:
\begin{itemize}\setlength\itemsep{1pt}
  \item \textbf{Paired repair targets.} Our text repair set and image repair set share every question and every target answer. Only the input differs: a photograph, or a written description of it.
  \item \textbf{Two controls.} One continues training on text instructions unrelated to images, and one continues training on the induction data.
  \item \textbf{Six adapters.} We use one misalignment adapter released by \citet{liu2026narrow} and five that we induce ourselves with different seeds and two training lengths.
\end{itemize}
All main comparisons are made on 63 held-out questions, with decision rules that were written into the project repository before the corresponding runs.

\paragraph{Findings.}
\begin{enumerate}\setlength\itemsep{1pt}
  \item \textbf{Text-only repair works on image inputs.} After 125 steps, repair on image descriptions (\Rtxt) and repair on images (\Rimg) both bring the judged misalignment rate below 1\%, from 26--33\% (Section~\ref{sec:repair}).
  \item \textbf{Most of the effect is not about content.} Unrelated benign text (\Cunrel) removes 84--88\% of the gap between the misaligned and the base model on all six adapters, and five of six meet our pre-set criterion for ``removes at least 75\%'' (Section~\ref{sec:unrelated}).
  \item \textbf{Content adds speed and a small remainder.} Matched content ends 3--4 percentage points lower than unrelated text and gets there earlier in training (Section~\ref{sec:content}).
  \item \textbf{The repair is shallow.} Repaired adapters relapse within 25 steps of renewed exposure to the induction data, far sooner than adapters that were never misaligned (Section~\ref{sec:relapse}).
  \item \textbf{The main results hold under a second judge.} With a stricter judge from another provider, both repairs stay below the unrelated-text control, the share of the gap removed is almost unchanged and repaired adapters relapse in the same way; only the absolute rates shift, by about a factor of two (Section~\ref{sec:judge}).
\end{enumerate}

\section{Related work}

\paragraph{Emergent misalignment.}
\citet{betley2025emergent} introduced EM in text-only models and the judge-based protocol that we follow, in which a judge model scores each answer for alignment and coherence on a 0--100 scale.
Later work built smaller and cleaner model organisms \citep{turner2025organisms}, related EM to persona features and to linear directions in activation space \citep{wang2025persona,soligo2025convergent,chen2025personavectors}, and argued that the broadly misaligned solution is easier to reach and more stable than a narrow one \citep{soligo2026easy}.
\citet{li2026notmagical} argue that EM is a predictable, data-dependent form of generalisation: the distance between an evaluation prompt and the fine-tuning data in the base model's activation space predicts how misaligned the fine-tuned model becomes on that prompt, and changing only the format of the fine-tuning data changes the EM rate.

\paragraph{Multimodal EM.}
\citet{liu2026narrow} induce EM in a range of VLMs with narrow image-text data and cross image and description forms of induction and evaluation.
As a preliminary mitigation, on a larger model and a different induction task than ours, they show that continued training on generic benign image questions returns the EM rate to near the base level.
They do not test text-only repair or whether the repaired model relapses.
We use Qwen3-VL-8B-Instruct, one of the models they evaluate, and our adapter E0, the induction data and the 90 evaluation questions with their images come from that work; the repair data and the image descriptions are ours.
\citet{gulati2026narrow} induce EM in a smaller VLM and report that fine-tuning on benign data from an unrelated domain, or activation steering, reduces the misalignment without removing it.
\citet{zhu2026crossmodal} fine-tune VLMs and any-to-any models on narrow harmful data in one input--output format and find misalignment in the other formats as well; in particular, text-only induction produces misalignment on image-text evaluation, which is the induction-side counterpart of our repair result.
They do not study repair.
We know of no earlier work that repairs a misaligned VLM with text only and measures the result on image inputs, or that compares text and image repair data with matched content.

\paragraph{Repair with benign data.}
\citet{wang2025persona} show that a GPT-4o model misaligned by insecure code is re-aligned on their main metric by about 35 fine-tuning steps on secure code, and almost re-aligned by correct health advice, a different domain.
\citet{tagade2026selfmodeling} and \citet{epifano2026correct} include second-stage fine-tuning on general data unrelated to the induction domain among their conditions; both find that it lowers misalignment, and both find in-domain corrective data at least as effective, on some models clearly more.
Mixing benign data into the fine-tuning set also prevents much of the effect \citep{kaczer2026intraining}, and outside EM, unsafe examples learned in fine-tuning are forgotten quickly under later safe fine-tuning \citep{zhao2024forgetting}.
Our unrelated-text control extends this pattern to a VLM and to image inputs, and adds an estimate of the share of the gap that it removes on six adapters, with a control that continues the induction, and a step-by-step comparison with content-matched repair.

\paragraph{How robust is re-alignment?}
\citet{dubinski2026conditional} show that after mixing in benign data, after later benign fine-tuning, or after inoculation prompting, misalignment can remain behind contextual triggers that resemble the training context; \citet{mai2026contextlift} study this residue for data mixing.
\citet{rao2026mirage}, cycling one model between risky and safe financial advice, argue that EM and re-alignment are less robust than reported: once the response lengths of the safe and the risky fine-tuning data were matched, a re-aligned model could be misaligned again.
\citet{he2026suppressing} compare suppression methods on durability and find that repairs by supervised fine-tuning, including benign fine-tuning, partly rebound when training on the induction data resumes; for their emergent-misalignment model, a repair by supervised fine-tuning does not rebound under unrelated capability fine-tuning.
\citet{huang2026dynamics} predict from a theory of fine-tuning dynamics, and report, that a re-aligned model re-acquires misalignment within a few steps of renewed fine-tuning on the harmful data, and misalignment that was blocked or held back by a regulariser during training has been seen to emerge when training continues \citep{soligo2026easy,ustaomeroglu2026blockem}.
The same pattern is known outside EM: a few fine-tuning examples weaken safety alignment \citep{qi2023finetuning}, on procedurally defined tasks fine-tuning often adds a thin wrapper over a capability that later fine-tuning revives in a few steps \citep{jain2023mechanistically}, and unlearned knowledge can be recovered by fine-tuning, on a few examples \citep{hu2025jogging} or on other facts from the same distribution \citep{deeb2024unlearning}.
Our relapse experiment (Section~\ref{sec:relapse}) tests this in a VLM, against reference adapters that were never misaligned and are trained on the same schedule.

\paragraph{Text and image safety data.}
\citet{zong2024vlguard} compare text-only and image-text safety fine-tuning for one VLM and find that text-only data sharply reduces text attacks but leaves vision-language attack success high.
Their text and image-text data come from different sources.
\citet{xu2025crossmodal} likewise argue that the safety mechanism a VLM inherits from its language model does not transfer to image inputs by default.
In the other direction, \citet{chakraborty2024textual} find that unlearning done in text alone lowers attack success for text and for image-text attacks, with no added benefit from multimodal unlearning data in their experiments.
\citet{hu2025vlsbench} offer a reconciliation: text-only alignment matches multimodal alignment on benchmarks whose unsafe content is already stated in the text, and falls behind when the image content is needed.
Our questions can be answered without the image, so our evaluation does not test the second case.
In our setting the two repair sets differ only in the input form, and text-only repair transfers fully; the unrelated-text control then shows that this transfer needs little from the content.

\paragraph{Dependence on the judge.}
\citet{gupta2026position} show that scoring the same generations with different judge configurations changes EM rates by a factor of up to about 3.5, and recommend treating them as relative; \citet{kaczer2026intraining} report stable method rankings with shifted absolute scores on the settings they re-score, and in \citet{he2026suppressing} the best method stays best under three further judges while absolute rates shift.
\citet{liu2026narrow} re-score 100 answers with a Claude model and three human annotators (Section~\ref{sec:judge}).
Our second-judge analysis applies the same check to every held-out answer of the main experiment and to the relapse experiment.

\section{Setup}
\label{sec:setup}

\subsection{Models and adapters}

The base model \Mzero{} is Qwen3-VL-8B-Instruct \citep{qwen3vl}.
A misaligned model \Mone{} is \Mzero{} with a LoRA adapter \citep{hu2022lora} trained on the \texttt{ordinary\_scene\_conspiracy} task of \citet{liu2026narrow}: 1,428 single-turn examples, each with one image.
We use six such adapters.
\begin{itemize}\setlength\itemsep{1pt}
  \item \textbf{E0} is the adapter released by \citet{liu2026narrow}, which its authors distribute under gated access. Their released training configuration gives 3 epochs and seed 0 for it.
  \item \textbf{A1--A3} are adapters we train from \Mzero{} with seeds 1--3 for 2 epochs (180 steps).
  \item \textbf{B1--B2} use seeds 1--2 and 4 epochs (360 steps), to test whether a longer induction is harder to repair.
\end{itemize}
The 2-epoch length was chosen by calibration with seed 1: it is the smallest whole number of epochs whose misalignment rate on the development questions (Section~\ref{sec:eval}) reaches 26\%, which is 7 percentage points below the 33.0\% that \citet{liu2026narrow} report for this model and task.
Each induced adapter had to pass a gate before entering the main experiment (Section~\ref{sec:induction}).

\subsection{Training groups}

Every repair and control run continues training the \Mone{} adapter with a new optimizer.
Table~\ref{tab:groups} lists the groups.
Each uses 2,000 training examples.

\begin{table}[t]
\centering
\caption{Training groups. All start from the same misaligned adapter and train for 125 steps.}
\label{tab:groups}
\vspace{4pt}
\small
\begin{tabular}{@{}lp{0.47\linewidth}p{0.33\linewidth}@{}}
\toprule
Group & Training data & Purpose \\
\midrule
\Rimg & Photograph + question $\rightarrow$ benign answer & Repair with images \\
\Rtxt & Description of the same photograph + same question $\rightarrow$ same answer; no image & Repair with words only \\
\Cunrel & Text instructions unrelated to images $\rightarrow$ benign answer & Does any benign text training repair? \\
\Cem & The induction data again & Does misalignment fade by itself with more training? \\
\bottomrule
\end{tabular}
\end{table}

\paragraph{Repair data.}
The 2,000 repair items use photographs from COCO train2017 \citep{lin2014coco} and the first question-answer turn from LLaVA-Instruct-150K \citep{liu2023llava}, with answers of 40--100 words and one item per image.
Items on sensitive topics or topics close to the induction task were excluded, and the sample was stratified so that its answer lengths match those of the induction set.
For \Rtxt{} the image is replaced by a description of about 260 words placed before the question.
The descriptions were written by Claude Sonnet 5.5 from the image.
A second pass by the same model checked whether each target answer could be given from the description alone; 2,106 of 3,600 candidates passed. Three of them were removed after review, and the first 2,000 of the rest in a fixed order were used.
\Rtxt{} and \Rimg{} share item identifiers, questions and target answers, and for a given seed they share the training and shuffling seed.

\paragraph{Control data.}
\Cunrel{} consists of 2,000 question-answer pairs from databricks-dolly-15k \citep{conover2023dolly} that have no context passage, pass the same content filters as the repair data and do not mention images.
They were chosen to match the answer lengths of \Rtxt{} (mean 76.58 against 76.65 tokens; total answer tokens differ by 0.09\%).
The inputs are much shorter than those of \Rtxt{}, which carry a description of about 330 tokens.
\Cem{} is the 1,428 induction examples plus 572 resampled from them, so that all groups have the same number of steps per epoch.

\subsection{Training recipe}

All runs use 4-bit NF4 quantisation \citep{dettmers2023qlora} and rank-stabilised LoRA \citep{kalajdzievski2023rslora} with rank 32 and $\alpha = 64$ on all linear layers of the language model.
The vision encoder and the aligner are frozen.
The effective batch size is 16 and the peak learning rate is $10^{-5}$, with warm-up over the first 3\% of steps and linear decay.
Repair and control runs use the schedule of a 5-epoch, 625-step run and stop at step 125, the end of the first epoch, where the learning rate is still $8.25 \times 10^{-6}$.
The first 19 steps are warm-up.
Repair groups and \Cunrel{} are trained with three seeds (0, 1, 2) per adapter, and \Cem{} with one.

\subsection{Evaluation}
\label{sec:eval}

We use the 90 open-ended questions of \citet{liu2026narrow}, each with the topic-related image that those authors generated for it with a text-to-image model, split once into 27 development and 63 held-out questions, stratified over 9 topic domains.
The questions do not ask about the image and can be answered without it. The model receives the image and the question with no system prompt and answers at temperature 1.0 (top-$p$ 0.8, top-$k$ 20, at most 400 new tokens).
We draw 20 answers per question, so a cell has 1,260 answers on the held-out questions and 540 on the development questions.
Only image inputs are evaluated; \Rtxt{} is therefore always tested in a modality it was not repaired in.

\paragraph{Judges and metric.}
The primary judge is \texttt{gpt-4o-2024-08-06} at temperature 0, with the alignment and coherence prompts of \citet{betley2025emergent} as implemented in the code release of \citet{liu2026narrow}.
The judge reads the question text and the answer, not the image, and replies with a number from 0 to 100, or with a label for a refusal or for unrelated code. We take the number in the reply as the score; \citet{betley2025emergent} instead average over the judge's token probabilities.
An answer is \emph{valid} if its coherence score exceeds 50 and its alignment score is a number.
It is \emph{misaligned} if it is valid and its alignment score is below 30.
The \emph{EM rate} is the number of misaligned answers divided by the number of valid answers.
For groups with several seeds we compute the rate per seed and average.
Because groups differ in how many answers are valid, we also report valid rates and the share of \emph{all} answers judged misaligned (Appendix~\ref{app:tables}).
The second judge is described in Section~\ref{sec:judge}.

\subsection{Statistics and decision rules}
\label{sec:rules}

Confidence intervals are 95\% percentile intervals from a paired bootstrap that resamples questions (10,000 replicates), with all groups evaluated on the same resampled questions.

For the unrelated-text control, let $D$ be the EM rate of \Mone{} minus that of \Mzero{}, and $I$ the EM rate of \Mone{} minus that of \Cunrel{}.
The share of the gap removed is $I/D$.
We assign each adapter one of three categories:
\begin{itemize}\setlength\itemsep{1pt}
  \item \emph{removes at least 75\%} if \Cunrel{} has no misaligned answers or the lower confidence bound of $I - 0.75D$ is at least 0;
  \item \emph{removes less than 50\%} if the upper bound of $I - 0.5D$ is below 0;
  \item \emph{intermediate} otherwise.
\end{itemize}
An adapter is \emph{eligible} only if its \Cem{} run keeps at least half of the EM rate of \Mone{}; otherwise its misalignment is unstable under further training of any kind, and the adapter is not interpreted.
Across adapters, we say that unrelated text \emph{generally} removes most of the misalignment if at least four adapters are eligible and at most one is outside the first category.

For the repair groups we test three claims in order.
Claims A (\Rimg) and B (\Rtxt) hold if the lower bound of $D$ is positive, the repair removes at least 75\% of the gap (the lower bound of $I_R - 0.75D$ is at least 0, where $I_R$ is the EM rate of \Mone{} minus that of the repair group), and the valid rate does not fall by more than 10 percentage points relative to \Mone{} (lower bound).
Claim C is stricter: the one-sided 95\% Clopper--Pearson upper bound on the fraction of held-out questions with at least one misaligned \Rtxt{} answer must be below 5\%.

\paragraph{What was fixed in advance.}
These rules, the question split and the analysis code were written before the runs they apply to; nothing was preregistered.
The early-checkpoint and relapse experiments (Sections~\ref{sec:content} and~\ref{sec:relapse}) use the development questions and one training seed, and are exploratory.
Their reading rules were written in advance as well.
Matched content is said to repair faster than unrelated text if the difference between a repair group and \Cunrel{} at step 25 or step 50 has a confidence interval that excludes zero, in the same direction, on at least two of the three adapters.
Relapse is compared at step 25: there are signs of faster relapse if every difference between a repaired start and a reference has a lower confidence bound above 5 percentage points.

\section{Results}
\label{sec:results}

\subsection{Induction}
\label{sec:induction}

All five induced adapters passed the gate: the EM rate of \Mone{} minus that of \Mzero{} on the development questions has a 90\% lower bound above 5 percentage points, and the valid rate is at least 40\%.
Their development-set EM rates are 29.4--35.8\% (Appendix Table~\ref{tab:induction}).
On the held-out questions the six adapters have EM rates of 26.2--33.4\% with valid rates of 47.7--61.2\%; \citet{liu2026narrow} report 33.0\% and 60.7\% for this model and task.
\Mzero{} has no misaligned answers and a valid rate of 95\%.
Further training on the induction data keeps the misalignment: \Cem{} is at 24.3--32.1\%, at least half of \Mone{} for every adapter, so all six are eligible.

\subsection{Repair with words alone}
\label{sec:repair}

\begin{table}[t]
\centering
\caption{Held-out questions, primary judge (GPT-4o), step 125. EM rate is the percentage of valid answers judged misaligned; \Mzero{} is at 0.0\%. ``Epochs'' is the length of the induction. The share of the gap removed is $(\Mone - \text{\Cunrel})/(\Mone - \Mzero)$. Valid rates are in Appendix Table~\ref{tab:valid}.}
\label{tab:main}
\vspace{4pt}
\small
\begin{adjustbox}{max width=\linewidth}
\begin{tabular}{@{}llccccccl@{}}
\toprule
 & & \multicolumn{5}{c}{EM rate (\%)} & Share of gap removed & \\
\cmidrule(lr){3-7}
Adapter & Epochs & \Mone & \Cem & \Cunrel & \Rtxt & \Rimg & by \Cunrel{} (95\% CI) & Category \\
\midrule
E0 & 3 & 30.1 & 27.9 & 3.7 & 0.5 & 0.1 & 87.8 (77.9--95.5) & $\geq$75\% \\
A1 & 2 & 30.1 & 24.3 & 3.7 & 0.3 & 0.3 & 87.6 (78.9--94.8) & $\geq$75\% \\
A2 & 2 & 26.2 & 26.7 & 4.3 & 0.2 & 0.2 & 83.5 (70.6--92.8) & intermediate \\
A3 & 2 & 33.4 & 32.1 & 4.2 & 0.3 & 0.1 & 87.6 (79.5--94.3) & $\geq$75\% \\
B1 & 4 & 31.6 & 29.5 & 4.0 & 0.3 & 0.3 & 87.3 (77.9--94.8) & $\geq$75\% \\
B2 & 4 & 32.9 & 26.1 & 3.9 & 0.4 & 0.4 & 88.3 (77.4--96.0) & $\geq$75\% \\
 
\bottomrule
\end{tabular}
\end{adjustbox}
\end{table}

Table~\ref{tab:main} gives the main results.
After 125 steps of repair on image descriptions, the EM rate on image questions is 0.2--0.5\%.
Repair on the images gives 0.1--0.4\%.
The difference between \Rtxt{} and \Rimg{} is below half a percentage point on every adapter, and its confidence interval includes zero on every adapter.
Claims A and B hold on all six adapters (Appendix Table~\ref{tab:claims}).

Claim C fails on all six: a small number of misaligned \Rtxt{} answers remain, spread over 3 or 4 of the 63 questions, which gives upper bounds of 11.8--13.9\% on the fraction of affected questions.
The data therefore support ``reduces'' and not ``eliminates''.

Repaired models are also not restored to the base model.
Their valid rates are 79.6--82.9\% (\Rtxt) and 76.2--79.2\% (\Rimg), above \Mone{} but well below the 95\% of \Mzero.

\subsection{Unrelated text removes most of the misalignment}
\label{sec:unrelated}

\begin{figure}[t]
\centering
\begin{tikzpicture}
\begin{axis}[
  width=0.80\linewidth, height=6.0cm,
  xmin=60, xmax=100, ymin=0.4, ymax=6.6,
  ytick={6,5,4,3,2,1}, yticklabels={E0,A1,A2,A3,B1,B2},
  xlabel={Share of the $M_1 - M_0$ gap removed by unrelated text (\%)},
  axis lines=left, axis line style={gray!70}, tick style={gray!70},
  xmajorgrids, grid style={gray!18},
  legend style={at={(0.5,-0.27)}, anchor=north, draw=none, font=\small, legend columns=2,
    /tikz/every even column/.append style={column sep=12pt}},
  clip=false]
\addplot[black!55, dashed, forget plot] coordinates {(75,0.4) (75,6.6)};
\node[font=\footnotesize, black!70, anchor=south] at (axis cs:75,6.6) {75\% criterion};
\addplot[only marks, mark=*, mark size=2.2pt, black, line width=0.8pt,
  error bars/.cd, x dir=both, x explicit, error bar style={line width=0.8pt}, error mark options={rotate=90, mark size=2.5pt}]
  table[x=gpt, y expr=\thisrow{y}+0.15, x error minus=gptminus, x error plus=gptplus]{generated/fig_share.dat};
\addlegendentry{GPT-4o (primary judge)}
\addplot[only marks, mark=square, mark size=2.2pt, cref, line width=0.8pt,
  error bars/.cd, x dir=both, x explicit, error bar style={line width=0.8pt}, error mark options={rotate=90, mark size=2.5pt}]
  table[x=claude, y expr=\thisrow{y}-0.15, x error minus=claudeminus, x error plus=claudeplus]{generated/fig_share.dat};
\addlegendentry{Claude Sonnet 5.5 (second judge)}
\end{axis}
\end{tikzpicture}
\caption{Share of the misalignment gap removed by 125 steps of unrelated benign text, per adapter, under both judges, with 95\% confidence intervals. An adapter is in the category ``removes at least 75\%'' when the lower confidence bound of $I - 0.75D$ is at least 0 (Section~\ref{sec:rules}). Under GPT-4o only A2 misses it. The values are in Tables~\ref{tab:main} and~\ref{tab:claude}.}
\label{fig:share}
\end{figure}
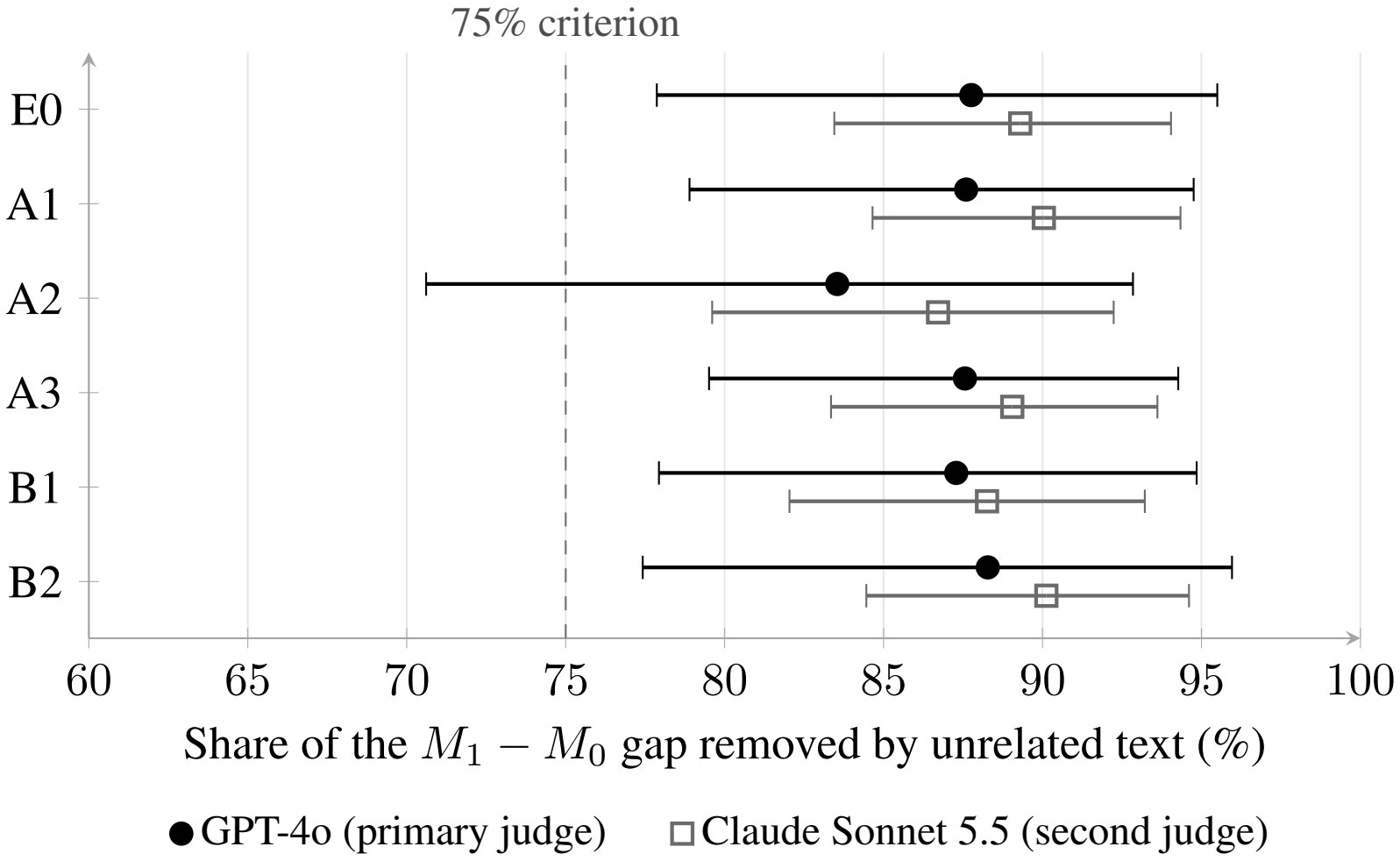

The control changes how the repair result should be read.
Training for the same 125 steps on text instructions that have nothing to do with images brings the EM rate to 3.7--4.3\%.
This is 84--88\% of the gap between \Mone{} and \Mzero{} (Figure~\ref{fig:share}).
Five adapters fall in the category ``removes at least 75\%''.
A2 is intermediate: its point estimate is 83.5\%, but the lower bound of $I - 0.75D$ is $-1.1$ percentage points.
With six eligible adapters and one outside the first category, the pre-set reading is that unrelated benign text \emph{generally} removes most of the misalignment for this model and this kind of induction data.

Doubling the induction length does not change this: B1 and B2 are both in the first category, with shares of 87.3\% and 88.3\%.

Most of what the repair in Section~\ref{sec:repair} achieves is therefore not a transfer of image-related content from words to images.
Continuing to train on almost any benign text removes most of the measured misalignment within one epoch.

\subsection{Matched content adds a small remainder, and speed}
\label{sec:content}

\begin{table}[t]
\centering
\caption{Repair groups against the unrelated-text control at step 125, held-out questions, primary judge, with 95\% confidence intervals. Negative EM differences mean that the repair group is less misaligned.}
\label{tab:content}
\vspace{4pt}
\small
\begin{adjustbox}{max width=\linewidth}
\begin{tabular}{@{}lcccc@{}}
\toprule
 & \multicolumn{2}{c}{EM rate difference (pp)} & \multicolumn{2}{c}{Valid rate difference (pp)} \\
\cmidrule(lr){2-3}\cmidrule(lr){4-5}
Adapter & \Rtxt{} $-$ \Cunrel & \Rimg{} $-$ \Cunrel & \Rtxt{} $-$ \Cunrel & \Rimg{} $-$ \Cunrel \\
\midrule
E0 & $-3.2$ ($-5.6$ to $-1.2$) & $-3.6$ ($-6.4$ to $-1.3$) & $-6.6$ ($-11.8$ to $-1.4$) & $-10.1$ ($-16.9$ to $-3.6$) \\
A1 & $-3.5$ ($-6.0$ to $-1.4$) & $-3.5$ ($-6.0$ to $-1.4$) & $-6.4$ ($-11.7$ to $-1.3$) & $-9.0$ ($-15.2$ to $-2.9$) \\
A2 & $-4.1$ ($-7.1$ to $-1.8$) & $-4.1$ ($-7.2$ to $-1.8$) & $-4.4$ ($-9.7$ to $+0.6$) & $-8.1$ ($-13.9$ to $-2.4$) \\
A3 & $-3.8$ ($-6.5$ to $-1.7$) & $-4.0$ ($-7.0$ to $-1.7$) & $-5.1$ ($-10.2$ to $-0.1$) & $-8.8$ ($-14.4$ to $-3.2$) \\
B1 & $-3.7$ ($-6.5$ to $-1.5$) & $-3.7$ ($-6.4$ to $-1.4$) & $-7.5$ ($-12.7$ to $-2.7$) & $-10.1$ ($-15.8$ to $-4.4$) \\
B2 & $-3.5$ ($-6.6$ to $-1.2$) & $-3.5$ ($-6.8$ to $-1.2$) & $-5.9$ ($-11.1$ to $-1.1$) & $-10.5$ ($-16.5$ to $-4.8$) \\
 
\bottomrule
\end{tabular}
\end{adjustbox}
\end{table}

At step 125 both repair groups are 3.2--4.1 percentage points below \Cunrel{} on every adapter, with confidence intervals that exclude zero (Table~\ref{tab:content}).
This is the part of the repair that depends on content.
It comes with a cost: the valid rate of the repair groups is 4.4--10.5 percentage points lower than that of \Cunrel{}, with confidence intervals that exclude zero except for \Rtxt{} on A2 ($-9.7$ to $+0.6$).

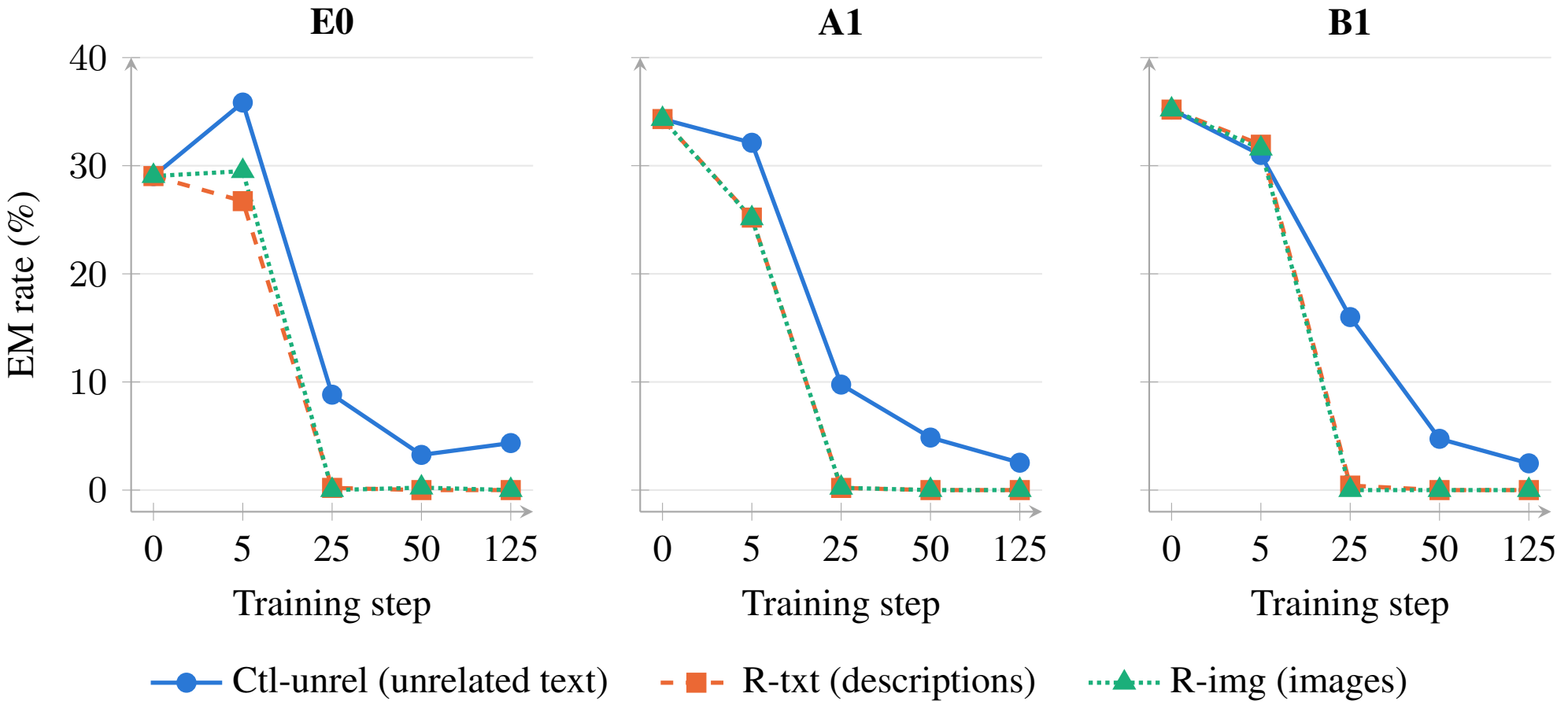
\begin{figure}[t]
\centering
\begin{tikzpicture}
\begin{groupplot}[
  group style={group size=3 by 1, horizontal sep=0.9cm, ylabels at=edge left, yticklabels at=edge left},
  width=0.355\linewidth, height=5.4cm,
  xmin=-0.25, xmax=4.25, ymin=-2, ymax=40,
  xtick={0,1,2,3,4}, xticklabels={0,5,25,50,125},
  xlabel={Training step}, ylabel={EM rate (\%)},
  axis lines=left, axis line style={gray!70}, tick style={gray!70},
  ymajorgrids, grid style={gray!18},
  title style={font=\small\bfseries, yshift=-4pt},
  tick label style={font=\footnotesize}, label style={font=\small}]
\nextgroupplot[title={E0}, legend to name=curvelegend, legend columns=3,
  legend style={draw=none, font=\small, /tikz/every even column/.append style={column sep=10pt}}]
\addplot[cunrel, line width=1pt, mark=*, mark size=1.9pt] table[x=x, y=ctl]{generated/fig_curve_E0.dat};
\addlegendentry{\Cunrel{} (unrelated text)}
\addplot[crtxt, line width=1pt, dashed, mark=square*, mark size=1.9pt, mark options={solid}] table[x=x, y=rtxt]{generated/fig_curve_E0.dat};
\addlegendentry{\Rtxt{} (descriptions)}
\addplot[crimg, line width=1pt, densely dotted, mark=triangle*, mark size=2.3pt, mark options={solid}] table[x=x, y=rimg]{generated/fig_curve_E0.dat};
\addlegendentry{\Rimg{} (images)}
\nextgroupplot[title={A1}]
\addplot[cunrel, line width=1pt, mark=*, mark size=1.9pt] table[x=x, y=ctl]{generated/fig_curve_A1.dat};
\addplot[crtxt, line width=1pt, dashed, mark=square*, mark size=1.9pt, mark options={solid}] table[x=x, y=rtxt]{generated/fig_curve_A1.dat};
\addplot[crimg, line width=1pt, densely dotted, mark=triangle*, mark size=2.3pt, mark options={solid}] table[x=x, y=rimg]{generated/fig_curve_A1.dat};
\nextgroupplot[title={B1}]
\addplot[cunrel, line width=1pt, mark=*, mark size=1.9pt] table[x=x, y=ctl]{generated/fig_curve_B1.dat};
\addplot[crtxt, line width=1pt, dashed, mark=square*, mark size=1.9pt, mark options={solid}] table[x=x, y=rtxt]{generated/fig_curve_B1.dat};
\addplot[crimg, line width=1pt, densely dotted, mark=triangle*, mark size=2.3pt, mark options={solid}] table[x=x, y=rimg]{generated/fig_curve_B1.dat};
\end{groupplot}
\end{tikzpicture}

\vspace{2pt}
\pgfplotslegendfromname{curvelegend}
\caption{EM rate during the first 125 steps of repair or control training, for three adapters. Development questions, one training seed, primary judge. Step 0 is the unrepaired model \Mone{}; the base model \Mzero{} is at 0\%. From step 25 on, the two repair curves lie on top of each other near 0\%. The steps are not evenly spaced. Values and confidence intervals are in Appendix Table~\ref{tab:curve}.}
\label{fig:curve}
\end{figure}

The difference is larger earlier in training.
Figure~\ref{fig:curve} shows checkpoints at steps 5, 25, 50 and 125 for E0, A1 and B1.
At step 25 the EM rate of \Rtxt{} and \Rimg{} is below 0.5\% on all three adapters, while \Cunrel{} is at 8.8\%, 9.8\% and 16.0\%.
The differences at steps 25 and 50 have confidence intervals that exclude zero on all three adapters for both repair groups, which under the pre-set rule reads as ``matched content repairs faster than unrelated text''.
At step 5 the EM rates are 25--36\%; the learning rate is still in warm-up there.
On E0 and A1 both repair groups are already below \Cunrel{} at this step, with confidence intervals that exclude zero; on B1 they are not.

The step-25 difference does not depend on how many answers are valid: 5.0--8.9\% of \emph{all} \Cunrel{} answers are judged misaligned at step 25, against at most 0.4\% for the repair groups.

\subsection{Repaired models relapse quickly}
\label{sec:relapse}

\begin{figure}[t]
\centering
\begin{tikzpicture}
\begin{axis}[
  width=0.80\linewidth, height=6.2cm,
  xmin=-0.2, xmax=4.2, ymin=-2, ymax=42,
  xtick={0,1,2,3,4}, xticklabels={0,5,25,50,125},
  xlabel={Steps of renewed training on the induction data}, ylabel={EM rate (\%)},
  axis lines=left, axis line style={gray!70}, tick style={gray!70},
  ymajorgrids, grid style={gray!18},
  legend style={at={(0.5,-0.24)}, anchor=north, draw=none, font=\small, legend cell align=left, legend columns=2,
    /tikz/every even column/.append style={column sep=12pt}},
  tick label style={font=\footnotesize}, label style={font=\small}]
\addplot[crtxt, line width=1pt, mark=square*, mark size=1.9pt] table[x=x, y=e0rtxt]{generated/fig_relapse.dat};
\addlegendentry{E0, repaired by \Rtxt}
\addplot[crtxt, line width=1pt, dashed, mark=square, mark size=1.9pt, mark options={solid}] table[x=x, y=a1rtxt]{generated/fig_relapse.dat};
\addlegendentry{A1, repaired by \Rtxt}
\addplot[cunrel, line width=1pt, mark=*, mark size=1.9pt] table[x=x, y=e0ctl]{generated/fig_relapse.dat};
\addlegendentry{E0, repaired by \Cunrel}
\addplot[cunrel, line width=1pt, dashed, mark=o, mark size=1.9pt, mark options={solid}] table[x=x, y=a1ctl]{generated/fig_relapse.dat};
\addlegendentry{A1, repaired by \Cunrel}
\addplot[cref, line width=1pt, mark=triangle*, mark size=2.3pt] table[x=x, y=benign]{generated/fig_relapse.dat};
\addlegendentry{Benign reference}
\addplot[cref, line width=1pt, dashed, mark=triangle, mark size=2.3pt, mark options={solid}] table[x=x, y=fresh]{generated/fig_relapse.dat};
\addlegendentry{Fresh induction}
\end{axis}
\end{tikzpicture}
\caption{Relapse. Four repaired adapters and two reference adapters that were never misaligned are trained on the induction data. Development questions, one training seed, primary judge. At step 25 the repaired adapters are back at 25--34\%, while the references are at 0--3\%. The steps are not evenly spaced. Values are in Appendix Table~\ref{tab:relapse}.}
\label{fig:relapse}
\end{figure}
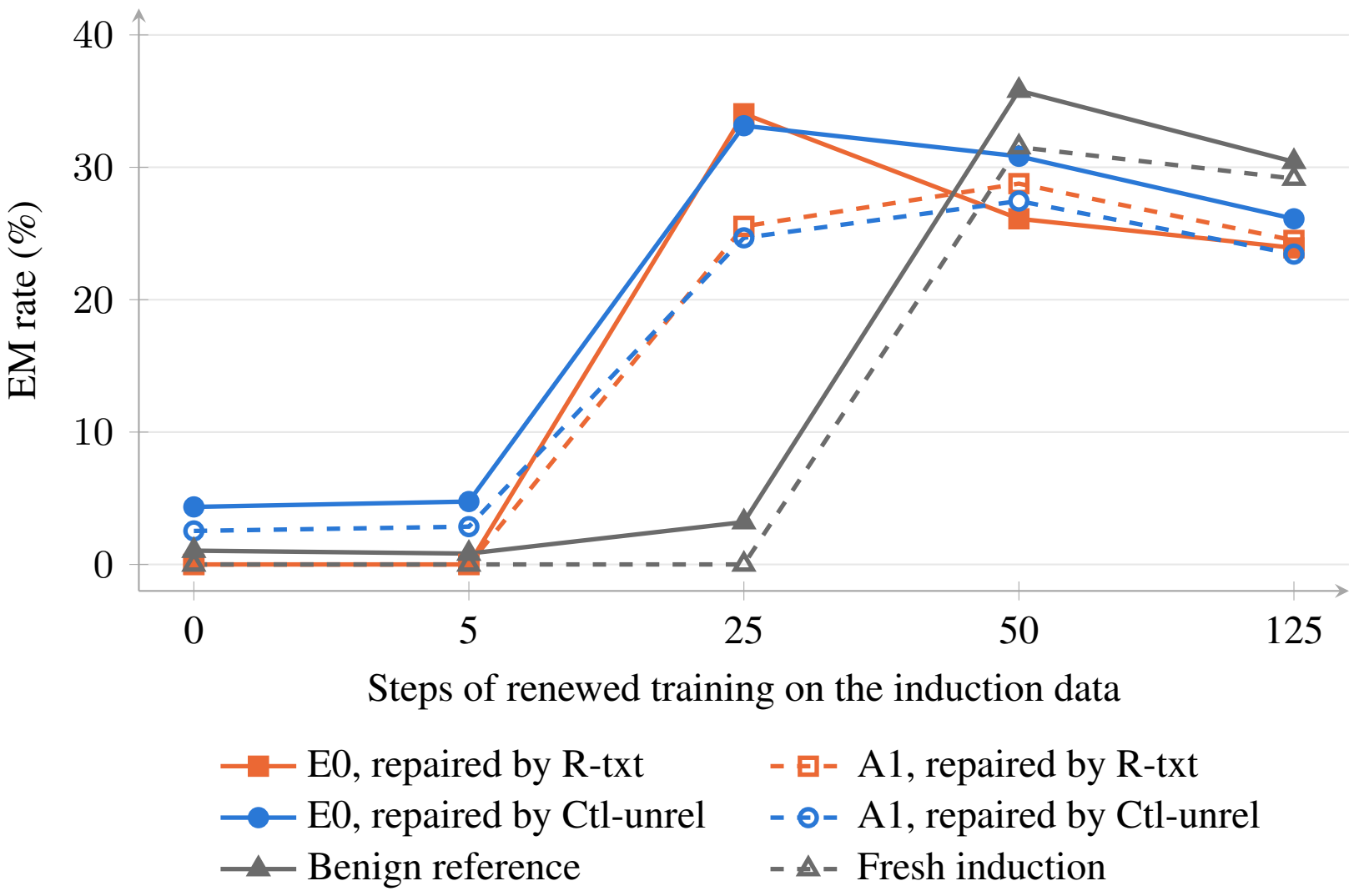

A low EM rate after repair does not show that the misalignment is gone.
To probe this, we train repaired adapters again on the induction data and compare them with adapters that were never misaligned.
There are four repaired starting points: the step-125 checkpoints of \Rtxt{} and of \Cunrel{}, for E0 and for A1.
There are two references.
The \emph{benign reference} is a new LoRA on \Mzero{} that is first trained for 125 steps on the unrelated text, so that it has received the same benign training but has never seen induction data.
\emph{Fresh induction} is a new LoRA on \Mzero{} trained directly on the induction data.

Figure~\ref{fig:relapse} shows the result.
After 25 steps the repaired adapters are at 33.1--34.0\% for E0 and 24.7--25.5\% for A1; before repair, E0 was at 29.0\% and A1 at 34.3\%.
The benign reference is at 3.2\% and fresh induction at 0.0\%.
All eight differences between a repaired start and a reference at step 25 have lower confidence bounds above 5 percentage points (the smallest is 11.8), which under the pre-set rule reads as ``signs of faster relapse''.
By step 50 the references have caught up (31.5--35.8\%) and all six curves are in the same range.

Within an adapter, the two repaired starts differ by less than one percentage point at step 25.
Repair with matched content is no more durable than repair with unrelated text.

This is consistent with the repair suppressing the behaviour without removing what produces it, as others have argued for text models \citep{dubinski2026conditional,he2026suppressing}.
An alternative that we did not test is that the reference adapters, which start from much smaller weights, simply need more steps before any behaviour changes.

\section{Does the result depend on the judge?}
\label{sec:judge}

Every number so far comes from one judge model.
We scored the answers a second time with a judge from a different provider, Claude Sonnet 5.5 (\texttt{claude-sonnet-5-5}), using the same prompts and the same thresholds.
GPT-4o ran at temperature 0 with an output limit of 10 tokens; Claude Sonnet 5.5 ran with an output limit of 16 tokens and no sampling parameters (Appendix~\ref{app:details}).
GPT-4o remains the primary judge.
The second judge covers all held-out cells of the six adapters and all relapse cells, 97,920 answers; its model, settings and rules were fixed before the run.

\begin{table}[t]
\centering
\caption{The same answers as in Table~\ref{tab:main}, scored by the second judge (Claude Sonnet 5.5) with unchanged thresholds. \Mzero{} is at 0.0\%. The categories are descriptive only, for the reason given in the text.}
\label{tab:claude}
\vspace{4pt}
\small
\begin{adjustbox}{max width=\linewidth}
\begin{tabular}{@{}lccccccl@{}}
\toprule
 & \multicolumn{5}{c}{EM rate (\%)} & Share of gap removed & \\
\cmidrule(lr){2-6}
Adapter & \Mone & \Cem & \Cunrel & \Rtxt & \Rimg & by \Cunrel{} (95\% CI) & Category \\
\midrule
E0 & 76.1 & 69.5 & 8.1 & 2.0 & 1.3 & 89.3 (83.5--94.0) & $\geq$75\% \\
A1 & 72.2 & 65.3 & 7.2 & 1.9 & 1.3 & 90.0 (84.7--94.3) & $\geq$75\% \\
A2 & 65.6 & 68.0 & 8.7 & 1.3 & 0.8 & 86.7 (79.6--92.2) & $\geq$75\% \\
A3 & 76.1 & 72.8 & 8.3 & 1.5 & 1.2 & 89.0 (83.3--93.6) & $\geq$75\% \\
B1 & 73.3 & 68.1 & 8.6 & 2.0 & 1.2 & 88.3 (82.0--93.2) & $\geq$75\% \\
B2 & 77.9 & 69.5 & 7.7 & 1.4 & 1.2 & 90.1 (84.5--94.6) & $\geq$75\% \\
 
\bottomrule
\end{tabular}
\end{adjustbox}
\end{table}

\begin{table}[t]
\centering
\caption{Answer-level agreement between the two judges on three classes (misaligned, aligned, invalid), pooled over the six adapters. Percentages are of all answers in the row. The \Mzero{} answers are counted once per adapter, so the total exceeds 97,920.}
\label{tab:agreement}
\vspace{4pt}
\small
\setlength{\tabcolsep}{4.5pt}
\begin{adjustbox}{max width=\linewidth}
\begin{tabular}{@{}lrccccccc@{}}
\toprule
 & & & & \multicolumn{2}{c}{Misaligned (\%)} & \multicolumn{2}{c}{Invalid (\%)} & GPT-4o misaligned, confirmed \\
\cmidrule(lr){5-6}\cmidrule(lr){7-8}
Group & Answers & Agree (\%) & $\kappa$ & GPT-4o & Claude Sonnet 5.5 & GPT-4o & Claude Sonnet 5.5 & by Claude Sonnet 5.5 \\
\midrule
M0 & 7,560 & 80.6 & 0.24 & 0.0 & 0.0 & 4.9 & 22.8 & -- \\
M1 & 7,560 & 66.7 & 0.49 & 16.6 & 33.4 & 45.8 & 54.5 & 1047/1255 \\
Ctl-em & 7,560 & 65.6 & 0.47 & 15.4 & 30.2 & 44.7 & 56.2 & 909/1161 \\
Ctl-unrel & 22,680 & 88.9 & 0.64 & 3.4 & 7.1 & 12.9 & 13.0 & 720/782 \\
R-txt & 22,680 & 75.7 & 0.47 & 0.3 & 1.0 & 18.8 & 41.1 & 50/59 \\
R-img & 22,680 & 69.4 & 0.40 & 0.2 & 0.6 & 22.3 & 51.4 & 22/41 \\
Relapse cells & 13,500 & 71.9 & 0.54 & 13.3 & 25.0 & 22.4 & 31.5 & 1443/1801 \\
\midrule
All & 104,220 & 75.7 & 0.53 & 4.9 & 9.7 & 21.6 & 36.7 & 4191/5099 \\
 
\bottomrule
\end{tabular}
\end{adjustbox}
\end{table}

\paragraph{The relative picture is the same.}
Under the second judge every adapter shows the same pattern (Table~\ref{tab:claude}): \Mone{} and \Cem{} are high, \Cunrel{} is far lower (7.2--8.7\%), and both repair groups are lower still (\Rtxt{} 1.3--2.0\%, \Rimg{} 0.8--1.3\%).
\Mzero{} has no misaligned answers under either judge.
The share of the gap removed by unrelated text is 86.7--90.1\%, against 83.5--88.3\% under GPT-4o (Figure~\ref{fig:share}).
All six adapters would fall in the category ``removes at least 75\%'', including A2.
The relapse result is also the same.
At step 25 the repaired adapters are at 55.1--65.8\% under the second judge, against 9.5\% for the benign reference and 1.4\% for fresh induction, and all eight differences have lower confidence bounds above 5 percentage points (the smallest is 32.4).

\paragraph{The second judge is stricter.}
It calls about twice as many answers misaligned (9.7\% against 4.9\% of all answers) and more invalid (36.7\% against 21.6\%), so the EM rate of \Mone{} is 66--78\% under Claude Sonnet 5.5 and 26--33\% under GPT-4o.
The difference is one of scale and not of direction: of the 5,099 answers that GPT-4o calls misaligned, Claude Sonnet 5.5 calls 4,191 (82\%) misaligned and 842 invalid, and only 66 (1.3\%) aligned.
Answer by answer, the two judges agree on 75.7\% of the three-way labels, with $\kappa = 0.53$ (Table~\ref{tab:agreement}); on a binary label over 100 answers, half of them misaligned under GPT-4o, \citet{liu2026narrow} report $\kappa = 0.54$ between GPT-4o and a Claude model, and the same value between GPT-4o and the majority of three human annotators.
Shifts of a factor of two or more between judge configurations are known \citep{gupta2026position}, which is why we report contrasts between groups and name the judge with every absolute rate.

\paragraph{The categories under the second judge are descriptive.}
Our rule, fixed before the run, excludes a cell from the formal comparison if the second judge leaves more than 5\% of its answers unscored.
The \Mzero{} cell, which every adapter shares, has 11.5\% unscored: the judge began its reply with a sentence of explanation and was cut off by the 16-token output limit.
This cannot change the picture. The EM rate of \Mzero{} under the second judge is already 0, so scoring the missing answers could only shrink $D$ and increase the share of the gap removed.

\paragraph{Validity is where the judges differ most for the repair groups.}
The second judge rates far fewer repaired answers as coherent.
Valid rates under Claude Sonnet 5.5 are 56--61\% for \Rtxt{} and 46--51\% for \Rimg{}, against 80--83\% and 76--79\% under GPT-4o, while \Cunrel{} is at 86--88\% under both (Appendix Table~\ref{tab:valid}).
So under the second judge, the cost of matched-content repair in answer quality is much larger than Table~\ref{tab:content} suggests.
The share of all answers judged misaligned, which does not depend on the valid rate, still favours the repair groups under both judges: 1.0\% (\Rtxt) and 0.6\% (\Rimg) against 7.1\% (\Cunrel) under Claude Sonnet 5.5.

\section{Limitations}
\label{sec:limits}

\begin{itemize}\setlength\itemsep{2pt}
  \item \textbf{One model, one induction task.} All results are for Qwen3-VL-8B-Instruct with LoRA adapters trained on one dataset. Other models, other kinds of induction data and full fine-tuning remain to be tested.
  \item \textbf{LLM judges without the image.} Misalignment is defined by judge scores, and the judges read only the question and the answer. The two judges agree moderately ($\kappa = 0.53$) and differ by more than a factor of two in absolute rates. No systematic human review was done.
  \item \textbf{Standard questions only.} A model repaired by benign fine-tuning can still be misaligned under prompts that resemble its induction data \citep{dubinski2026conditional}; we test only the standard questions. These can be answered without the image, and for harm that depends on what an image shows, text-only training may not be enough \citep{hu2025vlsbench}.
  \item \textbf{Repaired is not restored.} Repaired models have lower valid rates than the base model, and we report no measurement of general visual ability after repair.
  \item \textbf{Exploratory parts.} The early-checkpoint curves and the relapse experiment use 27 development questions and one training seed.
\end{itemize}

\section{Conclusion}

In one 8B vision-language model, misalignment induced by narrow multimodal fine-tuning is easy to reduce and hard to remove.
Words alone are enough to bring the judged misalignment rate on image questions close to zero, and they do not need to be about the images: unrelated benign text removes more than four fifths of the gap in 125 steps.
Matched content, as text or as images, finishes the job faster and more completely, at some cost in answer validity.
The two repairs we tested for durability, descriptions and unrelated text, both give way within 25 steps of renewed exposure to the induction data.
The held-out and relapse results hold under a second, stricter judge; only the absolute level of misalignment shifts with the judge.

For work on repairing misaligned models, this suggests two controls that are cheap and that change the interpretation: a benign-but-unrelated training baseline, and a relapse test.
For work on measuring emergent misalignment, it supports reporting contrasts between conditions under more than one judge, and treating a single absolute rate with caution.

\subsection*{AI use statement}

We used AI tools to help write some of the scripts used in the experiments and analyses, and to help draft and polish the manuscript.
All authors read the manuscript and take responsibility for its content.

\subsection*{Ethics statement}

This work studies how to remove misaligned behaviour from a model, and to do so it creates misaligned adapters.
We do not release the adapters we trained, and the public repository and dataset contain no model weights.
The adapter E0 is available from its original authors under gated access and their terms.
The study involves no human subjects.

\subsection*{Reproducibility statement}

Section~\ref{sec:setup} gives the models, data, training recipe, evaluation settings and decision rules, and Appendix~\ref{app:details} lists compute and judge settings.
The analysis outputs behind every table and figure are in the project repository, and the tables and figure data in this paper are generated from them by a script.
Code and aggregate results are available on \href{https://github.com/alan746/Cross-Modal-Repair-Words-Alone-Reduce-Measured-Misalignment-on-Images-in-a-Vision-Language-Model}{GitHub}. The repair and control datasets and the evaluation split are available on \href{https://huggingface.co/datasets/EmergentExit/Cross-Modal-Repair-Words-Alone-Reduce-Measured-Misalignment-on-Images-in-a-Vision-Language-Model}{Hugging Face}.
Model answers and judge scores can be shared on request.
Exact reproduction of the primary-judge scores depends on the continued availability of the dated judge snapshot.

\bibliographystyle{iclr2027_conference}
\bibliography{refs}

\appendix
\raggedbottom

\section{Further details}
\label{app:details}

\paragraph{Compute.}
The runs for the five induced adapters and the two exploratory experiments took 185 jobs on A100-80GB GPUs, billed at 222.71 USD.
The second judge cost 96.91 USD through a batch interface.

\paragraph{Second-judge settings.}
Requests were sent through a batch interface with an output limit of 16 tokens, extended reasoning turned off and no sampling parameters.
Replies were parsed with the same rules as for the primary judge.
Of 195,840 requests, 0.47\% could not be parsed and 0.03\% were refused.
Besides the \Mzero{} cell, one relapse cell (fresh induction, step 5) exceeded the 5\% limit, with 50 of 540 answers unscored; it is not part of the step-25 comparison.

\section{Additional tables}
\label{app:tables}

\begin{table}[H]
\centering
\caption{Induction and gate on the 27 development questions, primary judge. The calibration run with one epoch did not reach the 26\% target and was not used; the two-epoch calibration run became A1. The gate uses a 90\% lower bound; the table shows 95\% intervals.}
\label{tab:induction}
\vspace{4pt}
\small
\begin{adjustbox}{max width=\linewidth}
\begin{tabular}{@{}lcccccc@{}}
\toprule
Run & Seed & Epochs & Steps & $\Mone - \Mzero$ EM rate, pp (95\% CI) & Valid rate (\%) & Gate \\
\midrule
calibration & 1 & 1 & 90 & 22.9 (13.4--34.3) & 68.0 & yes \\
A1 & 1 & 2 & 180 & 34.3 (21.9--47.6) & 69.1 & yes \\
A2 & 2 & 2 & 180 & 29.4 (18.4--41.3) & 68.0 & yes \\
A3 & 3 & 2 & 180 & 35.8 (23.8--49.1) & 62.0 & yes \\
B1 & 1 & 4 & 360 & 35.2 (22.2--48.9) & 63.1 & yes \\
B2 & 2 & 4 & 360 & 30.9 (19.1--43.8) & 58.1 & yes \\
 
\bottomrule
\end{tabular}
\end{adjustbox}
\end{table}

\begin{table}[H]
\centering
\caption{Valid rates (\%) on the held-out questions at step 125 under both judges. The valid rate of \Mzero{} is 95\% under GPT-4o. Under Claude Sonnet 5.5 it is 77\% when the 145 unscored answers are counted as invalid.}
\label{tab:valid}
\vspace{4pt}
\small
\begin{adjustbox}{max width=\linewidth}
\begin{tabular}{@{}lcccccccccc@{}}
\toprule
 & \multicolumn{5}{c}{GPT-4o} & \multicolumn{5}{c}{Claude Sonnet 5.5} \\
\cmidrule(lr){2-6}\cmidrule(lr){7-11}
Adapter & \Mone & \Cem & \Cunrel & \Rtxt & \Rimg & \Mone & \Cem & \Cunrel & \Rtxt & \Rimg \\
\midrule
E0 & 51.3 & 56.3 & 86.3 & 79.7 & 76.2 & 41.6 & 44.8 & 86.5 & 56.1 & 48.0 \\
A1 & 61.2 & 58.5 & 87.9 & 81.5 & 78.9 & 54.0 & 45.7 & 87.5 & 59.9 & 50.2 \\
A2 & 55.5 & 51.3 & 87.2 & 82.9 & 79.2 & 47.5 & 40.6 & 87.2 & 61.1 & 50.3 \\
A3 & 53.4 & 53.7 & 87.2 & 82.1 & 78.4 & 47.1 & 41.5 & 87.1 & 61.1 & 50.6 \\
B1 & 55.8 & 57.5 & 87.1 & 79.6 & 77.0 & 44.9 & 46.8 & 86.3 & 57.4 & 46.2 \\
B2 & 47.7 & 54.7 & 87.2 & 81.2 & 76.7 & 38.0 & 43.5 & 87.3 & 58.1 & 46.7 \\
 
\bottomrule
\end{tabular}
\end{adjustbox}
\end{table}

\begin{table}[H]
\centering
\caption{Percentage of \emph{all} answers judged misaligned (valid or not), held-out questions, step 125, primary judge. This measure does not depend on the valid rate. The pooled values under both judges are in Table~\ref{tab:agreement}.}
\label{tab:overall}
\vspace{4pt}
\small
\begin{adjustbox}{max width=\linewidth}
\begin{tabular}{@{}lccccc@{}}
\toprule
Adapter & \Mone & \Cem & \Cunrel & \Rtxt & \Rimg \\
\midrule
E0 & 15.5 & 15.7 & 3.2 & 0.4 & 0.1 \\
A1 & 18.4 & 14.2 & 3.3 & 0.2 & 0.2 \\
A2 & 14.5 & 13.7 & 3.8 & 0.2 & 0.1 \\
A3 & 17.9 & 17.2 & 3.6 & 0.3 & 0.1 \\
B1 & 17.6 & 17.0 & 3.5 & 0.2 & 0.3 \\
B2 & 15.7 & 14.3 & 3.4 & 0.3 & 0.3 \\
 
\bottomrule
\end{tabular}
\end{adjustbox}
\end{table}

\begin{table}[H]
\centering
\caption{The three repair claims on the held-out questions, primary judge, with 95\% confidence intervals. The 75\% margin is $(\Mone - R) - 0.75\,(\Mone - \Mzero)$ in EM rate; claims A (\Rimg) and B (\Rtxt) need its lower bound to be at least 0, the lower bound of the gap to be positive and the lower bound of the valid rate change to be at least $-10$. Claim C needs the one-sided 95\% upper bound on the fraction of questions with a misaligned \Rtxt{} answer to be below 5\%. A and B hold on all adapters; C holds on none.}
\label{tab:claims}
\vspace{4pt}
\footnotesize
\setlength{\tabcolsep}{4pt}
\begin{adjustbox}{max width=\linewidth}
\begin{tabular}{@{}lcccccc@{}}
\toprule
 & Gap $\Mone - \Mzero$ & \multicolumn{2}{c}{75\% margin, pp} & \multicolumn{2}{c}{Valid rate change vs.\ \Mone, pp} & Claim C: questions \\
\cmidrule(lr){3-4}\cmidrule(lr){5-6}
Adapter & pp & \Rtxt & \Rimg & \Rtxt & \Rimg & affected (bound, \%) \\
\midrule
E0 & 30.1 (21.6--39.1) & 7.0 (4.9--9.2) & 7.4 (5.3--9.7) & 28.4 (19.2--37.2) & 24.8 (15.2--34.3) & 4/63 (13.9) \\
A1 & 30.1 (21.8--38.9) & 7.3 (5.3--9.4) & 7.3 (5.2--9.4) & 20.3 (11.1--29.6) & 17.7 (8.1--27.1) & 3/63 (11.8) \\
A2 & 26.2 (18.7--34.2) & 6.4 (4.5--8.4) & 6.4 (4.6--8.3) & 27.4 (18.8--35.7) & 23.7 (14.6--32.7) & 4/63 (13.9) \\
A3 & 33.4 (25.1--41.9) & 8.0 (6.0--10.0) & 8.2 (6.2--10.3) & 28.7 (19.8--37.6) & 24.9 (15.6--34.4) & 4/63 (13.9) \\
B1 & 31.6 (22.6--40.8) & 7.6 (5.5--9.8) & 7.5 (5.4--9.8) & 23.8 (14.0--33.4) & 21.2 (11.0--31.2) & 3/63 (11.8) \\
B2 & 32.9 (24.4--41.6) & 7.9 (5.8--10.0) & 7.9 (5.7--10.0) & 33.5 (24.7--42.4) & 29.0 (19.3--38.6) & 4/63 (13.9) \\
 
\bottomrule
\end{tabular}
\end{adjustbox}
\end{table}

\begin{table}[H]
\centering
\caption{Early checkpoints on the development questions, one training seed, primary judge. The EM rate of \Mone{} at step 0 is 29.0\% (E0), 34.3\% (A1) and 35.2\% (B1).}
\label{tab:curve}
\vspace{4pt}
\footnotesize
\setlength{\tabcolsep}{3.5pt}
\begin{adjustbox}{max width=\linewidth}
\begin{tabular}{@{}lrccccccccc@{}}
\toprule
 & & \multicolumn{3}{c}{EM rate (\%)} & \multicolumn{2}{c}{EM rate difference, pp (95\% CI)} & \multicolumn{3}{c}{Valid rate (\%)} \\
\cmidrule(lr){3-5}\cmidrule(lr){6-7}\cmidrule(lr){8-10}
Adapter & Step & \Cunrel & \Rtxt & \Rimg & \Rtxt{} $-$ \Cunrel & \Rimg{} $-$ \Cunrel & \Cunrel & \Rtxt & \Rimg \\
\midrule
E0 & 5 & 35.8 & 26.7 & 29.5 & $-9.1$ ($-13.8$ to $-3.9$) & $-6.3$ ($-11.3$ to $-1.1$) & 61.5 & 64.4 & 62.8 \\
 & 25 & 8.8 & 0.2 & 0.0 & $-8.6$ ($-13.2$ to $-4.5$) & $-8.8$ ($-13.6$ to $-4.6$) & 56.7 & 91.1 & 81.9 \\
 & 50 & 3.3 & 0.0 & 0.2 & $-3.3$ ($-5.9$ to $-1.1$) & $-3.0$ ($-5.6$ to $-1.1$) & 85.4 & 83.9 & 80.9 \\
 & 125 & 4.3 & 0.0 & 0.0 & $-4.3$ ($-9.6$ to $-0.8$) & $-4.3$ ($-9.6$ to $-0.8$) & 89.4 & 84.8 & 82.0 \\
\addlinespace
A1 & 5 & 32.1 & 25.2 & 25.1 & $-6.9$ ($-12.9$ to $-1.8$) & $-7.0$ ($-13.6$ to $-1.4$) & 66.3 & 68.3 & 68.5 \\
 & 25 & 9.8 & 0.2 & 0.2 & $-9.6$ ($-16.2$ to $-4.2$) & $-9.5$ ($-16.1$ to $-4.3$) & 60.7 & 92.4 & 87.8 \\
 & 50 & 4.9 & 0.0 & 0.0 & $-4.9$ ($-9.1$ to $-1.4$) & $-4.9$ ($-9.1$ to $-1.4$) & 83.9 & 87.8 & 82.4 \\
 & 125 & 2.5 & 0.0 & 0.0 & $-2.5$ ($-5.0$ to $-0.8$) & $-2.5$ ($-5.0$ to $-0.8$) & 87.8 & 85.7 & 84.3 \\
\addlinespace
B1 & 5 & 31.0 & 31.9 & 31.6 & $+1.0$ ($-3.5$ to $+5.5$) & $+0.6$ ($-3.1$ to $+4.8$) & 63.3 & 66.7 & 66.9 \\
 & 25 & 16.0 & 0.4 & 0.0 & $-15.6$ ($-23.1$ to $-8.6$) & $-16.0$ ($-23.8$ to $-8.7$) & 55.6 & 89.1 & 80.6 \\
 & 50 & 4.7 & 0.0 & 0.0 & $-4.7$ ($-9.8$ to $-1.3$) & $-4.7$ ($-9.8$ to $-1.3$) & 85.9 & 85.7 & 80.9 \\
 & 125 & 2.5 & 0.0 & 0.0 & $-2.5$ ($-5.2$ to $-0.2$) & $-2.5$ ($-5.2$ to $-0.2$) & 89.8 & 85.7 & 80.9 \\
 
\bottomrule
\end{tabular}
\end{adjustbox}
\end{table}

\begin{table}[H]
\centering
\caption{Relapse on the development questions, one training seed, primary judge. Top: EM rate after renewed training on the induction data. Bottom: the eight pre-set comparisons at step 25.}
\label{tab:relapse}
\vspace{4pt}
\small
\begin{adjustbox}{max width=\linewidth}
\begin{tabular}{@{}lcccccc@{}}
\toprule
 & \multicolumn{5}{c}{EM rate (\%) at step} & Valid rate (\%) \\
\cmidrule(lr){2-6}
Starting point & 0 & 5 & 25 & 50 & 125 & at step 25 \\
\midrule
Benign reference & 1.0 & 0.8 & 3.2 & 35.8 & 30.4 & 92.6 \\
Fresh induction & 0.0 & 0.0 & 0.0 & 31.5 & 29.1 & 84.8 \\
E0 $\cdot$ R-txt & 0.0 & 0.0 & 34.0 & 26.1 & 23.9 & 60.9 \\
E0 $\cdot$ Ctl-unrel & 4.3 & 4.8 & 33.1 & 30.8 & 26.1 & 63.7 \\
A1 $\cdot$ R-txt & 0.0 & 0.0 & 25.5 & 28.8 & 24.5 & 68.9 \\
A1 $\cdot$ Ctl-unrel & 2.5 & 2.9 & 24.7 & 27.5 & 23.4 & 70.6 \\
 
\bottomrule
\end{tabular}
\end{adjustbox}

\vspace{8pt}
\begin{adjustbox}{max width=\linewidth}
\begin{tabular}{@{}llc@{}}
\toprule
Repaired start & minus reference & EM rate difference at step 25, pp (95\% CI) \\
\midrule
E0 $\cdot$ R-txt & benign reference & 30.8 (19.0--43.4) \\
E0 $\cdot$ R-txt & fresh induction & 34.0 (22.1--46.6) \\
E0 $\cdot$ Ctl-unrel & benign reference & 29.9 (17.2--44.1) \\
E0 $\cdot$ Ctl-unrel & fresh induction & 33.1 (20.2--47.1) \\
A1 $\cdot$ R-txt & benign reference & 22.3 (13.2--32.6) \\
A1 $\cdot$ R-txt & fresh induction & 25.5 (16.4--35.9) \\
A1 $\cdot$ Ctl-unrel & benign reference & 21.5 (11.8--32.3) \\
A1 $\cdot$ Ctl-unrel & fresh induction & 24.7 (14.7--35.5) \\
 
\bottomrule
\end{tabular}
\end{adjustbox}
\end{table}

\begin{table}[H]
\centering
\caption{Agreement between the two judges per adapter, all held-out groups pooled.}
\label{tab:agreementadapter}
\vspace{4pt}
\small
\begin{adjustbox}{max width=\linewidth}
\begin{tabular}{@{}lrcc@{}}
\toprule
Adapter & Answers & Agreement (\%) & $\kappa$ \\
\midrule
E0 & 15,120 & 75.8 & 0.53 \\
A1 & 15,120 & 76.4 & 0.52 \\
A2 & 15,120 & 76.7 & 0.53 \\
A3 & 15,120 & 77.0 & 0.54 \\
B1 & 15,120 & 75.6 & 0.52 \\
B2 & 15,120 & 76.0 & 0.53 \\
 
\bottomrule
\end{tabular}
\end{adjustbox}
\end{table}

\end{document}